\documentclass[sigconf]{acmart}

\AtBeginDocument{%
  }

\setcopyright{acmcopyright}
\copyrightyear{2026}
\acmYear{2026}
\acmDOI{XXXXXXX.XXXXXXX}

\acmConference[Conference acronym 'XX]{Make sure to enter the correct
  conference title from your rights confirmation emai}{June 03--05,
  2018}{Woodstock, NY}
\acmPrice{15.00}
\acmISBN{978-1-4503-XXXX-X/18/06}

\usepackage{enumitem}
\usepackage{booktabs}
\setlist[itemize]{topsep=4pt, partopsep=0pt, parsep=0pt, itemsep=2pt}

\begin{document}

\title{Overlap‑Aware Soft‑InfoNCE for Fine‑Grained Emotion Classification}

\author{Jing Meng}
\email{jm4y17@southamptonalumni.ac.uk}
\orcid{0009-0009-5823-2932}
\authornotemark[1]
\affiliation{%
  \institution{School of Electronics and Computer Science\\University of Southampton}
  \city{Southampton}
  \country{United Kingdom}
  \postcode{SO17 1BJ}
}

\author{Xinyu Hu}
\email{xinyu.hu3@mail.mcgill.ca}
\orcid{0000-0001-7463-7467}
\affiliation{%
  \institution{School of Information Studies\\McGill University}
  \city{Montreal}
  \state{Quebec}
  \country{Canada}
  \postcode{H3A 0G4}
}


\begin{abstract}
Fine-grained emotion classification (FEC), the task of distinguishing subtle distinctions among emotion categories, poses a challenging problem.
Previous studies have introduced various supervised contrastive learning (SCL) methods, which can be classified into three main approaches: reweighting, cluster-guided pairs, and hard-pair set mining to optimise ambiguous boundaries. 
In this paper, we propose \textbf{Overlap‑Aware Soft‑Information Noise-Contrastive Estimation} (\textbf{OASI}\footnote{The code and data are released on https://github.com/mjjackey/OASI}), a contrastive loss that incorporates the annotation distribution to softly weight positive pairs and leverages the overlap of the raw label‑set Jaccard to suppress false‑negative signals in the contrastive denominator. 
SCL treats samples with ambiguous annotations in the GoEmotions dataset as hard negatives, while such pairs introduce potential false-negative signals and impair representation quality. Our approach mitigates this issue by utilising the dataset’s raw annotation statistics as auxiliary supervisory signals, and therefore complementing extra column information to the native dataset. 
Finally, we evaluate our method on GoEmotions, achieving state-of-the-art (SOTA) performance.
\end{abstract}



\maketitle

\section{Introduction}
\label{intro}
Emotion classification in the technology area aims to analyse and identify people’s mood, emotions and feelings from their writing or speech using natural language processing (NLP) techniques~\cite{al-milliEmotionDetectionSentiment2026}. 
The technique has been widely utilised and deployed across different fields, such as business data analysis, public opinion analysis, and mental health detection, etc ~\cite{9076035,zhouMentalHealthSafety2025, al-milliEmotionDetectionSentiment2026}. 
Despite the prevalence of emotion classification applications, some challenges have emerged, such as data imbalance ~\cite{al-milliEmotionDetectionSentiment2026}. 
Common approaches to address this problem include re-sampling, such as over-sampling and under-sampling, which add repeated samples from minority classes or reduce the majority class by eliminating redundant samples, respectively. 
Although re-sampling methods have many variants, oversampling can lead to overfitting, and undersampling causes abandonment of some proportion of available data~\cite{budaSystematicStudyClass2018}. 
To overcome these deficiencies, cost-sensitive learning was proposed, which incorporates predefined misclassification costs into model training ~\cite{2018Khancost-sensitive-leraning}. 
It weights errors asymmetrically, penalising costly mispredictions more heavily rather than assuming equal loss for all classification errors.

Besides, there is another challenge in emotion classification, namely ambiguity in context, distinguishing between emotions with subtle differences and exploring nuanced expressions in semantically similar utterances, which is called FEC ~\cite{al-milliEmotionDetectionSentiment2026, gongTripleviewFrameworkFinegrained2025, chenAdversarialMetricLearning2026}. 
FEC contains more emotion labels, typically 28 or 32, compared with coarse-grained emotion classification \cite{demszkyGoEmotionsDatasetFinegrained2020, rashkinEmpatheticOpendomainConversation2019}. 
With the diversity of finer-grained emotion labels, two difficulties arise. First, some emotions with the same class label are semantically diverse. 
In addition, emotions classified into different classes have similarities. 
These two conditions are difficult for humans to distinguish \cite{zhaoSurveyDeepLearningbased2017}. 
Second, the majority of the utterance instances are classified into a few prominent classes, which is called a long-tailed data distribution \cite{cuiClassbalancedLossBased2019}. 
Recently, approaches based on contrastive learning in both self-supervised and supervised conditions have performed strongly on these two challenges. 
These approaches mainly utilise reweighting, cluster-level pairs, and hard-pair set exploitation strategies. Specifically, hard-pair sets encompass hard positives, i.e., intra-class but semantically diverse pairs, and hard negatives, i.e., inter-class but semantically similar pairs ~\cite{sureshNotAllNegatives2021, chenLabelawareHyperbolicEmbeddings2023, tuTrainingfreeDebiasingFramework2023, yuEmotionanchoredContrastiveLearning2024, yangCMVCMultiViewClustering2025}. 


In this paper, we propose \textbf{OASI}, a contrastive learning objective for FEC. 
Different from prior works that construct contrastive pairs purely based on filtered single-target labels, we keep the complete raw multi‑label annotation information even under the single‑label benchmark setting. To summarise, the main contributions of this work are three‑fold: \\
1). We leverage original multi-annotator annotations statistics as a complement to the official train/dev/test dataset split. \\
2). We propose Overlap‑Aware Soft‑InfoNCE, a modified supervised contrastive loss that incorporates annotator voting distributions to softly re‑weight positive pairs for FEC. \\
3). We introduce a label‑set overlap‑aware weighting strategy to mitigate false‑negative pairs caused by annotation ambiguity. \\
4). We conduct comprehensive experiments on GoEmotions, comparing against representative existing SOTA methods and demonstrating the effectiveness of our proposed components.



\section{Related Work}
\label{sec:related_work}
\textbf{Contrastive Learning for FEC. }
The key challenge of FEC involves identifying subtle ambiguities with confusable overlaps. Recent works have focused on SCL methods. Contrastive learning methods show extraordinary capabilities in separating negative samples and aggregating positive samples, which are split into self-supervised and supervised variants. Self-supervised contrastive learning builds positive pairs that rely only on data augmentation \cite{chen2020simple,gaoSimCSESimpleContrastive2021, xuSimCSEImprovingContrastive2023,yangCMVCMultiViewClustering2025}. SCL and its PLM fine-tuning adaptation use class labels to define the positive set that all samples from the same class are treated as positives\cite{khosla2020supervised,gunel2021supervised}. 


Label-aware Contrastive Loss(LCL) \cite{sureshNotAllNegatives2021} increases the weight of hard negatives by introducing a weighting network followed by a dual-model strategy. HypEmo\cite{chenLabelawareHyperbolicEmbeddings2023} integrates a label hierarchy to improve the embedding representations by projecting embeddings to hyperbolic space. TACO \cite{gongTripleviewFrameworkFinegrained2025} adopts a triple-view framework with cluster-guided contrastive, cross-entropy, and label-disentangled losses. However, it relies on dynamically clustered pseudo-labels and suffers from heavy computational overhead via batch-level K-Means clustering for ambiguous samples.
Above fixed metric learning methods struggle to separate hard negatives and aggregate hard positives properly \cite{chenAdversarialMetricLearning2026}. Adversarial metric learning (AML) alleviates this issue via a pairwise min-max regularisation objective, which introduces an extra discriminator module. However, the introduced adversarial parameters and loss weights also bring extra training complexity and hyperparameter sensitivity.
Driven by advances in large language models (LLMs), multiple LLM-based FEC methods have been proposed. EICL uses in-context learning for FEC~\cite{EICL}, and EmoLLMs builds emotion-specialised LLMs and annotation utilities for affective analysis~\cite{liuEmoLLMsSeriesEmotional2024}. 
Nevertheless, FEC is still rendered challenging by subtle differences between affective categories.

\noindent
\textbf{False‑negative Mitigation in SCL. }
\label{sec:false-negative}
The false‑negative problem is a well‑known bottleneck for SCL~\cite{chuang2020debiased}.
When pairs treated as negatives according to hard labels are actually semantically similar, the contrastive objective pushes related representations apart and degrades overall quality.
Existing mitigation approaches fall into three major categories.
Some works identify false‑negatives based on representation similarity and adjust loss weights or mask noisy entries~\cite{wang2024mitigating}.
Another line leverages external models such as cross‑encoders to re‑rank and filter hard negatives, which introduces extra computational overhead~\cite{qu2021rocketqa}.
LCL method utilises pre‑defined inter‑label semantic relations to regularise pairwise loss terms~\cite{sureshNotAllNegatives2021}.
Nevertheless, these prior approaches do not exploit instance‑level raw multi‑label annotation priors that are naturally available in crowdsourced datasets such as GoEmotions. 

\noindent
\textbf{Crowdsourced Annotator Disagreement. }
\label{sec:ann_dis}
Subjective NLP, such as emotion classification, suffers from substantial annotator disagreement, where different crowd workers assign different labels to the same input text~\cite{demszkyGoEmotionsDatasetFinegrained2020, davani2022dealing}.
Prior research has argued that human label variation should be treated as useful signal instead of mere annotation noise~\cite{plank2022problem}.
One line of work, $\textbf{BERT}_\text{CDP+MLM}$, constructs soft label distributions by averaging all annotator votes for each instance, and uses these distributions as soft training targets for classification~\cite{singhTextBasedFineGrainedEmotion2024, davani2022dealing}.
Other work focuses on learning annotator‑specific perspective representations~\cite{mokhberian2024capturing}.
However, these methods treat annotator‑derived distributions for classification objectives or complement the hard-label objective with an annotation-specific target, but do not incorporate them into direct task-specific SCL. 


\section{Methodology}
\label{sec:methodology}
This section introduces our \textbf{Overlap‑Aware Soft‑InfoNCE} for FEC.
We derive two complementary prior signals from the raw crowdsourced annotations of GoEmotions: annotator voting distributions and raw label‑set overlap statistics.
The annotation distribution produces soft weights for positive contrastive pairs,
while label‑set Jaccard overlap is exploited to mitigate false‑negative pairs caused by annotation ambiguity.
Finally, we integrate these priors into a modified supervised contrastive objective, and conduct group-wise normalisation on these two weightings. 

\begin{figure*}[h]
  \centering
  \includegraphics[width=0.95\textwidth]{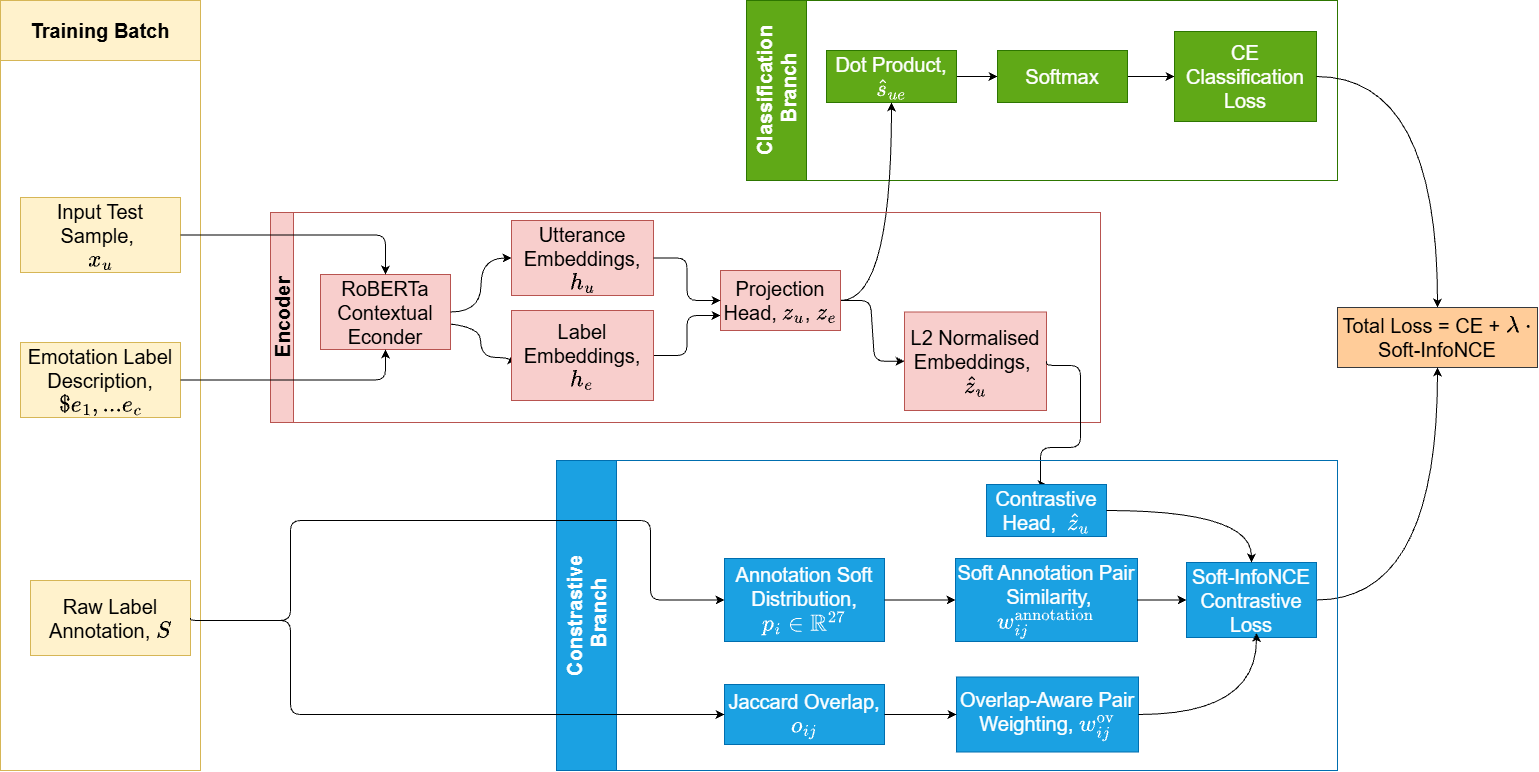}
  \caption{The framework of OASI. The input utterances and label descriptions are mapped through the same encoder to produce utterance embeddings $\boldsymbol h_u$ and label embeddings $\boldsymbol h_e$, respectively. Classification is performed by the dot product between $\boldsymbol h_u$ and $\boldsymbol h_e$, followed by softmax and instance-label matching cross-entropy loss $\mathcal L_\text{CE}$. The utterance embedding is also passed to a projection head for contrastive learning. We incorporate raw annotation distributions as pairwise soft weights to reweight positive pairs, and add raw annotator voting multi-label co-occurrence to the denominator of the contrastive learning objective to mitigate false negatives. Finally, we apply the Overlap-Aware Soft InfoNCE loss $\mathcal L_\text{OvSoftInfoNCE}$ to regularise the representation space. The final training objective is $\mathcal L_\text{total} = \mathcal L_\text{CE} + \lambda_\text{contrast} \mathcal L_\text{OvSoftInfoNCE}$.}
  \Description{}
  \vspace{0.3em}
  \label{fig:oasi_framework}
\end{figure*}

For classification, we adopt the instance‑label matching cross‑\allowbreak entropy loss  $\mathcal L_\text{CE}$ defined in TACO \cite{gongTripleviewFrameworkFinegrained2025}. 
The entire framework of our OASI is illustrated in Figure ~\ref{fig:oasi_framework}. The main parts are divided into three components: the Encoder, the Classification Branch, and the Contrastive Branch, which ultimately converge to the total loss. 


We distinguish hard negatives from false-negative contrastive pairs. Typical hard negatives have different labels but similar embedding semantics and offer useful supervision for learning representation boundaries. In multi-annotator datasets such as GoEmotions, false-negative pairs come from annotation ambiguity: samples may have different labels, while high label-set Jaccard overlap reveals annotator disagreement. Using these pairs as hard negatives may introduce noisy supervision due to blurred category boundaries.
Instead of binary classification of pairs, our overlap-aware weighting adopts a continuous soft strategy. High-overlap cross-class pairs receive reduced negative weights to weaken their penalty in InfoNCE, while low-overlap pairs remain full-weight hard negatives. This design avoids manually setting a hard threshold to separate false negatives and hard negatives.


\subsection{Annotation distributions from raw dataset}
\label{sec:annotation‑dist}
Note that, unlike prior work $\textbf{BERT}_\text{CDP+MLM}$~\cite{singhTextBasedFineGrainedEmotion2024}, we do not use the annotator voting distribution as a soft classification target. Instead, we compute pairwise similarity between distributions to weight positive contrastive pairs, while keeping the aggregated hard label for classification supervision.

In the GoEmotions dataset, each instance receives annotations from multiple crowd workers,
producing a set of emotion labels $S_i$ for each sample $i$.
Even though we adopt the single‑label benchmark where each training sample is assigned one hard target label $y_i$,
we retain the complete original multi‑label annotation set $S_i$ to capture annotator disagreement information.

We construct an empirical annotator voting distribution $\boldsymbol p_i\in\mathbb R^{C}$ for each sample $i$, where $C$ is the total number of emotion classes:
\begin{equation}
p_i[c] = \frac{\mathrm{Count}(c\in S_i)}{|S_i|},
\end{equation}
where $|S_i|$ is the total number of annotations collected for sample $i$.
$p_i[c]$ represents the fraction of annotators that assign emotion label $c$ to this uttrance out of all annotators. The fraction $p_i[c]$ can also be called a probability of emotion label $c$ for this utterance. Because there are 27 labels in the dataset, each utterance has a 27-dimensional probability vector.  

Based on these per‑sample distributions, we compute a pairwise annotator‑awareness weight $w^\text{annotation}_{ij}$
using cosine similarity between $\boldsymbol p_i$ and $\boldsymbol p_j$:
\begin{equation}
w^\text{annotation}_{ij}=
\frac{\boldsymbol p_i^\top \boldsymbol p_j}{\|\boldsymbol p_i\|_2 \|\boldsymbol p_j\|_2}.
\end{equation}
This weight quantifies the degree of agreement between the annotator voting patterns of samples $i$ and $j$.
\textbf{Importantly, $w^\text{annotation}_{ij}$ is only applied to positive pairs defined by the hard-label condition $y_i = y_j$},
and it re‑weights positive pairs instead of treating all positive samples equally as in standard SCL.

\subsection{Overlap-aware hard‑pair filtering}
\label{sec:overlap‑aware}
Under the single‑label benchmark setting, two samples with different hard labels ($y_i\neq y_j$) are treated as negative pairs for SCL.
Nevertheless, their original raw annotation sets $S_i$ and $S_j$ may still share many emotion labels,
forming semantically similar but false‑negative contrastive pairs.
To alleviate this issue, we leverage the Jaccard overlap computed over the raw label‑set $S_i$ and $S_j$,
rather than the filtered hard label $y_i$.

The Jaccard overlap between raw annotation sets is defined as:

\begin{equation}
o_{ij}=
\frac{|S_i \cap S_j|}{|S_i \cup S_j|},
\end{equation}
where $o_{ij}\in[0,1]$ measures the degree of label co‑occurrence from original crowd annotations.

We build an overlap‑aware suppression weight $w^\text{ov}_{ij}$ controlled by hyper‑parameters $\tau_o$ and $\alpha$:
\begin{equation}
w^\text{ov}_{ij}=
\begin{cases}
1 & o_{ij}\le \tau_o, \\
\exp\big(-\alpha \cdot o_{ij}\big) & o_{ij}> \tau_o.
\end{cases}
\end{equation}
When Jaccard overlap is low ($o_{ij}\le\tau_o$), the pair is regarded as a genuine negative and keeps full weight $1$.
For pairs with high raw‑label overlap ($o_{ij}>\tau_o$), we exponentially reduce their contribution in the contrastive loss denominator to suppress false‑negative signals.

We perform group-wise normalisation on pairwise weights for positive and negative pairs separately.
For each anchor i, denote $P_i$ and $N_i$ as its positive and negative candidate sets.
The normalised positive weight $\tilde{w}_{ij}^{annotation}$ for pair $(i,j)$ is:

$$\tilde{w}_{ij}^{annotation} = \frac{w_{ij}^{annotation}}{\sum_{j\in P_i} w_{ij}^{annotation}} \cdot |P_i|$$
Similarly, normalised negative overlap weight is calculated as:

$$\tilde{w}_{ij}^{ov} = \frac{w_{ij}^{ov}}{\sum_{j\in N_i} w_{ij}^{ov}} \cdot |N_i|$$
This normalisation ensures that the sum of weights within each anchor's positive/negative group remains equal to the number of pairs, which preserves the overall magnitude of contrastive loss.


\subsection{Overlap‑Aware Soft‑InfoNCE Loss}
\label{sec:loss‑function}
We first define positive and negative sample sets within each mini‑batch according to filtered hard labels:
\begin{align*}
P_i &= \{j \mid j\neq i,\ y_i = y_j\}, \\
N_i &= \{j \mid j\neq i,\ y_i \neq y_j\}.
\end{align*}

Our main objective is:


\begin{align}
\mathcal L_\text{OvSoftInfoNCE}
&= -\frac{1}{B}\sum_{i=1}^B \log \Bigg( \frac{\text{Numerator}_i}{\text{Denominator}_i} \Bigg),
\label{eq:ovsoftinfonce}
\\
\text{Numerator}_i &= \sum_{j\in P_i} \tilde{w}_{ij}^{annotation} \cdot \exp\left(\frac{\mathrm{sim}(\boldsymbol z_i,\boldsymbol z_j)}{\tau}\right), \\
\text{Denominator}_i &= \text{Numerator}_i 
+ \sum_{j\in N_i} \tilde{w}_{ij}^{ov} \cdot \exp\left(\frac{\mathrm{sim}(\boldsymbol z_i,\boldsymbol z_j)}{\tau}\right).
\end{align}

where $B$ denotes the mini-batch size, and $\tau$ is the temperature hyper‑\allowbreak parameter for contrastive logits.


Finally, we jointly optimise the contrastive loss together with the  cross‑entropy classification loss $\mathcal L_\text{CE}$:
\begin{equation}
\mathcal L_{\text{total}}=\mathcal L_{\text{CE}}+\lambda_{\text{contrast}}\cdot \mathcal L_\text{OvSoftInfoNCE},
\end{equation}
where $\lambda_{\text{contrast}}$ balances the magnitude between classification and contrastive objectives.
The backbone encoder is RoBERTa‑base, followed by a two‑layer projection head to produce label embedding $\boldsymbol z_e$ and contrastive learning embedding $\boldsymbol z_u$.

\section{Experiments}
\label{sec:experiments}

\subsection{Dataset and Pre-processing}
\label{sec:dataset}
As we previously stated, we use GoEmotions \cite{demszkyGoEmotionsDatasetFinegrained2020} which contains raw multi-annotator voting information, as our experimental dataset. 
The official version of raw GoEmotions includes three files: GoEmotion\_1.csv, GoEmotion\_2.csv, and GoEmotion\_3.csv. The official version also provides the train, dev, and test splits. We handle the raw GoEmotions files, calculate the raw annotation probability, and keep the raw multi-label set for each comment, i.e. each utterance. Then, we add these two additional pieces of information to the train, dev, and test splits by comparing with the calculated annotation distribution through the primary key: unique text ID.  Eventually, following the same filtering rule of previous work \cite{sureshNotAllNegatives2021,chenLabelawareHyperbolicEmbeddings2023,gongTripleviewFrameworkFinegrained2025, chenAdversarialMetricLearning2026}, we extract the single-labelled samples and omit the Neutral label. The final dataset description is shown in Table~\ref{tab:goemo}. Note that the numbers of train, dev, and test splits are the same as in previous work. 
\begin{table}[htbp]
  \begin{tabular}{ccccc}
    \toprule
    Dataset & Train & Dev & Test & \#Labels\\
    \midrule
    GoEmotions & 23,485 & 2,956 & 2,984 & 27\\
    \bottomrule
\end{tabular}
 \caption {The final statistics of pre-processed GoEmotions.}
\label{tab:goemo}
\vspace{-0.6em} 
\end{table}

\subsection{Experiments Setting}


\textbf{Baselines.} Following recent SOTA work, we evaluate against the same baseline families, which comprise Pre-trained language models (e.g. $RoBERTa_\text{base}$ ~\cite{liuRoBERTaRobustlyOptimized2019} and $ELECTRA\text{base}$ ~\cite{clarkELECTRAPretrainingText2020} etc.), coarse-grained emotion classification methods (e.g. SACL ~\cite{hu-etal-2023-supervised} and TFD ~\cite{tu-etal-2023-training} etc.), FEC methods(e.g., LCL ~\cite{sureshNotAllNegatives2021}, and HypEMO ~\cite{chenLabelawareHyperbolicEmbeddings2023} etc.) and LLMs methods (Emollama-chat-7b, and Emollama-chat-13b ~\cite{liuEmoLLMsSeriesEmotional2024}). 
Specifically, we take TACO ~\cite{gongTripleviewFrameworkFinegrained2025}, and AML ~\cite{chenAdversarialMetricLearning2026} as the strong SOTA baselines. We strictly follow official implementations and hyperparameter defaults to guarantee fairness, with additional development-set tuning applied for undocumented baseline settings.

\noindent
\textbf{Evaluation Metrics.}  Following prior work on long-tailed FEC, we report both macro-F1 and weighted-F1. Macro-F1 treats all classes equally and better evaluates model behaviour on rare emotion categories under imbalanced label distribution, whereas weighted-F1 weights each class by its number of instances and prioritises performance on majority classes. We also report overall classification accuracy, which measures the overall proportion of correctly predicted samples among all data points. 

\noindent
\textbf{Implementation Details.} We use roberta-base as the encoder backbone consistent with previous work, and we adopt hyperparameters following prior work: AdamW(initial learning rate $2\times10^{-5}$ with weight decay $0.001$), mini-batch size 64. For our OASI, we select hyperparameters via Bayesian search with a predefined composite objective on the validation set and finally choose temperature $\tau=0.07$, $\lambda=0.1$, $\alpha=5.0$, and $\tau_\alpha=0.5$. We run five random seeds and take the mean and standard deviation of the results. All other hyperparameters are consistent with the previous paper to ensure fair comparisons. 

\subsection{Main Results \& Analysis}
\label{sec:results}
\begin{table*}[t]
\centering
\small
\setlength{\tabcolsep}{4pt}
\begin{tabular}{lccc}
\toprule
Method & Acc$\uparrow$ & Weighted-F1$\uparrow$ & Macro-F1$\uparrow$ \\
\midrule
BERT$_\text{base}$ & 64.32$\pm$0.33 & 63.84$\pm$0.32 & 54.27$\pm$0.89 \\
RoBERTa$_\text{base}$ & 64.79$\pm$0.52 & 64.34$\pm$0.45 & 54.91$\pm$0.67 \\
ELECTRA$_\text{base}$ & 64.65$\pm$0.57 & 63.77$\pm$0.62 & 52.03$\pm$1.04 \\
\midrule
EmoBERTa & 64.67$\pm$0.51 & 64.36$\pm$0.49 & 54.94$\pm$0.72 \\
SACL & 64.71$\pm$0.54 & 64.42$\pm$0.47 & 54.96$\pm$0.89 \\
TFD & 64.83$\pm$0.42 & 64.41$\pm$0.50 & 55.59$\pm$1.09 \\
\midrule
BERT$_\text{CDP+MLM}$ & 64.98$\pm$0.40 & 64.56$\pm$0.34 & 55.84$\pm$0.93 \\
LCL & 65.22$\pm$0.39 & 64.55$\pm$0.47 & 54.48$\pm$1.27 \\
HypEMO & 64.81$\pm$0.46 & 64.30$\pm$0.39 & 53.59$\pm$1.14 \\
TACO & 65.97$\pm$0.38 & 65.42$\pm$0.40 & $\underline{58.23\pm0.99}$ \\
AML & $\underline{66.05\pm0.43}$ & $\underline{65.67\pm0.32}$ & 57.19$\pm$0.26 \\
\midrule
ChatGPT (zero-shot) & 34.61 & 35.64 & 29.45 \\
ChatGPT (eight-shot) & 33.90$\pm$0.60 & 34.88$\pm$0.58 & 28.87$\pm$0.53 \\
EmoLLaMA-chat-7B & 24.86 & 24.04 & 22.22 \\
EmoLLaMA-chat-13B & 28.35 & 27.85 & 23.06 \\
\midrule
\textbf{Ov-SoftInfoNCE (OASI, ours)} & \textbf{66.48$\pm$0.18} &  \textbf{65.84$\pm$0.19} & \textbf{59.46$\pm$0.36} \\
\midrule
$\Delta$ (OASI vs. best baseline) & \textbf{+0.43\%} & \textbf{+0.17\%}& \textbf{+1.23\%} \\
\bottomrule
\end{tabular}
\caption{Main FEC results on GoEmotions. We use the same baseline as indicated in the main table of AML~\cite{chenAdversarialMetricLearning2026}. $\pm$ behind each digit denotes the standard deviation of all results after 5 random-seed runs. The best and second-best results are marked in bold and underlined, respectively.} 

\label{tab:sota_goemotions}
\vspace{-0.6em} 
\end{table*}



As shown in Table~\ref{tab:sota_goemotions}, our proposed contrastive variants achieve modest accuracy and weighted-F1 on GoEmotions. Notably, we observe consistent gains in macro-F1, which serves as the primary evaluation metric for FEC under a long-tailed distribution. Our OASI obtains a macro-F1 of $59.46\pm0.36$, outperforming SOTA methods TACO ($58.23\pm0.99$) \cite{gongTripleviewFrameworkFinegrained2025} and AML ($57.19\pm0.26$) \cite{chenAdversarialMetricLearning2026} . The limited improvement in accuracy and weighted-F1 is reasonable since these metrics are dominated by majority classes in this long-tailed dataset. The macro-F1 gain verifies that our contrastive objective better learns representations for rare tail emotion categories, which is the core challenge highlighted in TACO. 

We next analyse the empirical behaviour of the two strongest baselines, TACO and AML, to contextualise the source of OASI’s improvements.
TACO adopts a triple-view contrastive framework, where instance-label contrastive learning is performed only over pre-filtered hard positives and hard negatives instead of all training samples. While its cluster-guided objective improves separation among confusing categories, the reliance on K-Means clustering introduces computational overhead, and the pseudo-labels are inferred purely from sample embeddings rather than the intrinsic annotation ambiguity in the original GoEmotions labels, limiting its ability to suppress false-negative pairs caused by ambiguous human annotations. 
AML, by contrast, learns an adversarial pairwise metric to distinguish hard positive and hard negative sample pairs. As observed in Table~\ref{tab:sota_goemotions}, AML achieves slightly better accuracy and weighted-F1 than TACO. Nevertheless, its macro-F1 remains lower. This discrepancy arises because AML’s adversarial min-max optimisation prioritises pairwise similarity discrimination, which mainly benefits majority head classes and lifts aggregate metrics such as accuracy and weighted-F1. However, it does not explicitly model annotation disagreement and label overlap, and lacks dedicated regularisation for tail classes. Thus, it fails to deliver consistent gains across rare categories, resulting in inferior macro-F1. 
Unlike these two approaches, our OASI directly incorporates raw multi-annotator statistics into the contrastive loss. It assigns soft weights to positive pairs and suppresses noisy negative signals according to label-set Jaccard overlap, rather than relying on dynamic clustering or adversarial metric learning. This design makes our model adaptively handle ambiguous samples without expensive online clustering or min-max optimisation.

\begin{table}[t]
\centering
\resizebox{\linewidth}{!}{
\begin{tabular}{lccccc}
\toprule
& Many-shot & Medium-shot & Few-shot & High-overlap & Low-overlap \\
\midrule
OASI & 0.6941 & 0.5396 & 0.5502 & 0.6312 & 0.5552 \\
\bottomrule
\end{tabular}
}
\caption{Aggregated per-class F1 over 5 seeds for OASI.}
\label{tab:oasi_f1}
\setlength{\belowcaptionskip}{-2.2em} 
\end{table}
We further dissect the performance across two orthogonal class grouping criteria: class size (many/medium/few), as shown in Table ~\ref{tab:oasi_f1}.
Under our proposed OASI, the many-shot classes achieve the highest F1 of 6941. Notably, few-shot classes obtain an F1 of 0.5502, outperforming medium-shot classes (0.5396), demonstrating that our weighted contrastive loss alleviates the performance degradation of rare classes under a long-tailed distribution. When partitioned by inter-class Jaccard overlap calculated from training-set raw multi-annotations, high-overlap categories achieve an average F1 of 0.6312, substantially exceeding low-overlap categories (0.5552). The performance gap verifies that our dual-weighted mechanism effectively exploits inter-class label overlap information and alleviates supervision noise originating from annotator disagreement.

\section{Conclusions}
\label{sec:conclusion}
Standard SSL treats cross-class pairs with ambiguous multi-annotator labels as hard negatives, while high label overlap from multi-annotator annotations introduces potential false-negative risks.
In this work, we propose \textbf{Overlap‑Aware Soft‑InfoNCE}, a contrastive learning framework for FEC under long-tailed label distributions, equipped with two complementary weighting mechanisms: annotation similarity weighting and label-set overlap Jaccard weighting. 
Empirical results on GoEmotions demonstrate that our full model achieves modest performance gains, especially for macro-F1, over all competitive baselines. 
Future work will explore more powerful weighting strategies to distinguish hard negatives from false negatives better, enabling us to upweight valid hard negatives and downweight annotation-noisy false-negative candidates, respectively. Furthermore, our dual-weight strategy can be extended to multi-target prediction tasks. 

\bibliographystyle{ACM-Reference-Format}
\bibliography{main}

@article{al-milliEmotionDetectionSentiment2026,
  title = {Emotion Detection and Sentiment Analysis of Textual Data},
  author = {{Al-Milli}, Nabeel and Elsoud, Esraa Abu and {Al-Shaikh}, Ala'a and Omar, Hani and AlNajjar, Asma},
  year = 2026,
  month = jun,
  journal = {Egyptian Informatics Journal},
  volume = {34},
  pages = {100976},
  issn = {11108665},
  doi = {10.1016/j.eij.2026.100976},
  urldate = {2026-07-17},
  langid = {english}
}

@inproceedings{chenAdversarialMetricLearning2026,
  title = {Adversarial Metric Learning for Fine-Grained Emotion Classification},
  booktitle = {Proceedings of the 64th {{Annual Meeting}} of the {{Association}} for {{Computational Linguistics}} ({{Volume}} 1: {{Long Papers}})},
  author = {Chen, Junfan and Wu, Sizhe and Zhang, Richong and Hu, Chunming},
  year = 2026,
  pages = {45087--45099},
  publisher = {Association for Computational Linguistics},
  address = {San Diego, California, United States},
  doi = {10.18653/v1/2026.acl-long.2089},
  urldate = {2026-07-17},
  langid = {english}
}

@inproceedings{chenLabelawareHyperbolicEmbeddings2023,
  title = {Label-Aware Hyperbolic Embeddings for Fine-Grained Emotion Classification},
  booktitle = {Proceedings of the 61st {{Annual Meeting}} of the {{Association}} for {{Computational Linguistics}} ({{Volume}} 1: {{Long Papers}})},
  author = {Chen, Chih Yao and Hung, Tun Min and Hsu, Yi-Li and Ku, Lun-Wei},
  year = 2023,
  pages = {10947--10958},
  publisher = {Association for Computational Linguistics},
  address = {Toronto, Canada},
  doi = {10.18653/v1/2023.acl-long.613},
  urldate = {2026-07-30},
  langid = {english}
}

@inproceedings{cuiClassbalancedLossBased2019,
  title = {Class-Balanced Loss Based on Effective Number of Samples},
  booktitle = {2019 {{IEEE}}/{{CVF Conference}} on {{Computer Vision}} and {{Pattern Recognition}} ({{CVPR}})},
  author = {Cui, Yin and Jia, Menglin and Lin, Tsung-Yi and Song, Yang and Belongie, Serge},
  year = 2019,
  month = jun,
  pages = {9260--9269},
  publisher = {IEEE},
  address = {Long Beach, CA, USA},
  doi = {10.1109/CVPR.2019.00949},
  urldate = {2026-07-30},
  copyright = {https://doi.org/10.15223/policy-029},
  isbn = {978-1-7281-3293-8},
  langid = {english}
}

@inproceedings{demszkyGoEmotionsDatasetFinegrained2020,
  title = {{{GoEmotions}}: {{A}} Dataset of Fine-Grained Emotions},
  shorttitle = {{{GoEmotions}}},
  booktitle = {Proceedings of the 58th {{Annual Meeting}} of the {{Association}} for {{Computational Linguistics}}},
  author = {Demszky, Dorottya and {Movshovitz-Attias}, Dana and Ko, Jeongwoo and Cowen, Alan and Nemade, Gaurav and Ravi, Sujith},
  year = 2020,
  pages = {4040--4054},
  publisher = {Association for Computational Linguistics},
  address = {Online},
  doi = {10.18653/v1/2020.acl-main.372},
  urldate = {2026-07-30},
  langid = {english}
}

@inproceedings{gongTripleviewFrameworkFinegrained2025,
  title = {A Triple-View Framework for Fine-Grained Emotion Classification with Clustering-Guided Contrastive Learning},
  booktitle = {Proceedings of the 63rd {{Annual Meeting}} of the {{Association}} for {{Computational Linguistics}} ({{Volume}} 1: {{Long Papers}})},
  author = {Gong, Junqing and Yang, Binhan and Shen, Wei},
  year = 2025,
  pages = {4970--4984},
  publisher = {Association for Computational Linguistics},
  address = {Vienna, Austria},
  doi = {10.18653/v1/2025.acl-long.247},
  urldate = {2026-07-17},
  langid = {english}
}

@inproceedings{rashkinEmpatheticOpendomainConversation2019,
  title = {Towards Empathetic Open-Domain Conversation Models: {{A}} New Benchmark and Dataset},
  shorttitle = {Towards Empathetic Open-Domain Conversation Models},
  booktitle = {Proceedings of the 57th {{Annual Meeting}} of the {{Association}} for {{Computational Linguistics}}},
  author = {Rashkin, Hannah and Smith, Eric Michael and Li, Margaret and Boureau, Y-Lan},
  year = 2019,
  pages = {5370--5381},
  publisher = {Association for Computational Linguistics},
  address = {Florence, Italy},
  doi = {10.18653/v1/P19-1534},
  urldate = {2026-07-30},
  langid = {english}
}

@article{singhTextBasedFineGrainedEmotion2024,
  title = {Text-Based Fine-Grained Emotion Prediction},
  author = {Singh, Gargi and Brahma, Dhanajit and Rai, Piyush and Modi, Ashutosh},
  year = 2024,
  month = apr,
  journal = {IEEE Transactions On Affective Computing},
  volume = {15},
  number = {2},
  pages = {405--416},
  issn = {1949-3045, 2371-9850},
  doi = {10.1109/TAFFC.2023.3298405},
  urldate = {2026-08-02},
  copyright = {https://ieeexplore.ieee.org/Xplorehelp/downloads/license-information/IEEE.html},
  langid = {english}
}

@inproceedings{sureshNotAllNegatives2021,
  title = {Not All Negatives Are Equal: {{Label-aware}} Contrastive Loss for Fine-Grained Text Classification},
  shorttitle = {Not All Negatives Are Equal},
  booktitle = {Proceedings of the 2021 {{Conference}} on {{Empirical Methods}} in {{Natural Language Processing}}},
  author = {Suresh, Varsha and Ong, Desmond},
  year = 2021,
  pages = {4381--4394},
  publisher = {Association for Computational Linguistics},
  address = {Online and Punta Cana, Dominican Republic},
  doi = {10.18653/v1/2021.emnlp-main.359},
  urldate = {2026-07-30},
  langid = {english}
}

@inproceedings{tuTrainingfreeDebiasingFramework2023,
  title = {A Training-Free Debiasing Framework with Counterfactual Reasoning for Conversational Emotion Detection},
  booktitle = {Proceedings of the 2023 {{Conference}} on {{Empirical Methods}} in {{Natural Language Processing}}},
  author = {Tu, Geng and Jing, Ran and Liang, Bin and Yang, Min and Wong, Kam-Fai and Xu, Ruifeng},
  year = 2023,
  pages = {15639--15650},
  publisher = {Association for Computational Linguistics},
  address = {Singapore},
  doi = {10.18653/v1/2023.emnlp-main.967},
  urldate = {2026-07-30},
  langid = {english}
}

@inproceedings{yuEmotionanchoredContrastiveLearning2024,
  title = {Emotion-Anchored Contrastive Learning Framework for Emotion Recognition in Conversation},
  booktitle = {Findings of the {{Association}} for {{Computational Linguistics}}: {{NAACL}} 2024},
  author = {Yu, Fangxu and Guo, Junjie and Wu, Zhen and Dai, Xinyu},
  year = 2024,
  pages = {4521--4534},
  publisher = {Association for Computational Linguistics},
  address = {Mexico City, Mexico},
  doi = {10.18653/v1/2024.findings-naacl.282},
  urldate = {2026-07-30},
  langid = {english}
}

@article{zhaoSurveyDeepLearningbased2017,
  title = {A Survey on Deep Learning-Based Fine-Grained Object Classification and Semantic Segmentation},
  author = {Zhao, Bo and Feng, Jiashi and Wu, Xiao and Yan, Shuicheng},
  year = 2017,
  month = apr,
  journal = {International Journal of Automation and Computing},
  volume = {14},
  number = {2},
  pages = {119--135},
  issn = {1476-8186, 1751-8520},
  doi = {10.1007/s11633-017-1053-3},
  urldate = {2026-07-30},
  langid = {english}
}

@ARTICLE{9076035,
  author={Lin, Yuan and Li, Jiaping and Yang, Liang and Xu, Kan and Lin, Hongfei},
  journal={IEEE Access}, 
  title={Sentiment Analysis With Comparison Enhanced Deep Neural Network}, 
  year={2020},
  volume={8},
  number={},
  pages={78378-78384},
  doi={10.1109/ACCESS.2020.2989424}}

@article{zhouMentalHealthSafety2025,
  title = {Mental Health Safety and Depression Detection in Social Media Text Data: {{A}} Classification Approach Based on a Deep Learning Model},
  shorttitle = {Mental Health Safety and Depression Detection in Social Media Text Data},
  author = {Zhou, Shiwen and Mohd, Masnizah},
  year = 2025,
  journal = {IEEE Access},
  volume = {13},
  pages = {63284--63297},
  issn = {2169-3536},
  doi = {10.1109/ACCESS.2025.3559170},
  langid = {english}
}

@article{budaSystematicStudyClass2018,
  title = {A Systematic Study of the Class Imbalance Problem in Convolutional Neural Networks},
  author = {Buda, Mateusz and Maki, Atsuto and Mazurowski, Maciej A.},
  year = 2018,
  month = oct,
  journal = {Neural Networks},
  volume = {106},
  pages = {249--259},
  issn = {08936080},
  doi = {10.1016/j.neunet.2018.07.011},
  urldate = {2026-09-27},
  langid = {english}
}

@ARTICLE{2018Khancost-sensitive-leraning,
  author={Khan, Salman H. and Hayat, Munawar and Bennamoun, Mohammed and Sohel, Ferdous A. and Togneri, Roberto},
  journal={IEEE Transactions on Neural Networks and Learning Systems}, 
  title={Cost-Sensitive Learning of Deep Feature Representations From Imbalanced Data}, 
  year={2018},
  volume={29},
  number={8},
  pages={3573-3587},
  doi={10.1109/TNNLS.2017.2732482}}

@article{yangCMVCMultiViewClustering2025,
  title = {{{CMVC}}+: {{A}} Multi-View Clustering Framework for Open Knowledge Base Canonicalization via Contrastive Learning},
  shorttitle = {Cmvc+},
  author = {Yang, Yang and Shen, Wei and Shu, Junfeng and Liu, Yinan and Curry, Edward and Li, Guoliang},
  year = 2025,
  month = may,
  journal = {IEEE Transactions On Knowledge and Data Engineering},
  volume = {37},
  number = {5},
  pages = {2296--2310},
  issn = {1041-4347, 1558-2191, 2326-3865},
  doi = {10.1109/TKDE.2025.3543423},
  urldate = {2026-07-30},
  copyright = {https://ieeexplore.ieee.org/Xplorehelp/downloads/license-information/IEEE.html},
  langid = {english}
}

@inproceedings{gaoSimCSESimpleContrastive2021,
  title = {{{SimCSE}}: Simple Contrastive Learning of Sentence Embeddings},
  shorttitle = {{{SimCSE}}},
  booktitle = {Proceedings of the 2021 {{Conference}} on {{Empirical Methods}} in {{Natural Language Processing}}},
  author = {Gao, Tianyu and Yao, Xingcheng and Chen, Danqi},
  year = 2021,
  pages = {6894--6910},
  publisher = {Association for Computational Linguistics},
  address = {Online and Punta Cana, Dominican Republic},
  doi = {10.18653/v1/2021.emnlp-main.552},
  urldate = {2026-08-07},
  langid = {english}
}

@inproceedings{xuSimCSEImprovingContrastive2023,
  title = {{{SimCSE}}++: {{Improving}} Contrastive Learning for Sentence Embeddings from Two Perspectives},
  shorttitle = {{{SimCSE}}++},
  booktitle = {Proceedings of the 2023 {{Conference}} on {{Empirical Methods}} in {{Natural Language Processing}}},
  author = {Xu, Jiahao and Shao, Wei and Chen, Lihui and Liu, Lemao},
  year = 2023,
  pages = {12028--12040},
  publisher = {Association for Computational Linguistics},
  address = {Singapore},
  doi = {10.18653/v1/2023.emnlp-main.737},
  urldate = {2026-08-02},
  langid = {english}
}

@inproceedings{chen2020simple,
  title={A Simple Framework for Contrastive Learning of Visual Representations},
  author={Chen, Ting and Kornblith, Simon and Norouzi, Mohammad and Hinton, Geoffrey},
  booktitle={Proceedings of the 37th International Conference on Machine Learning (ICML)},
  volume={119},
  pages={1597--1607},
  year={2020}
}

@inproceedings{khosla2020supervised,
  title={Supervised Contrastive Learning},
  author={Khosla, Prannay and Teterwak, Piotr and Wang, Chen and Sarna, Aaron and Tian, Yonglong and Isola, Phillip and Maschinot, Aaron and Liu, Ce and Krishnan, Dilip},
  booktitle={Advances in Neural Information Processing Systems (NeurIPS)},
  volume={33},
  pages={18661--18673},
  year={2020}
}

@inproceedings{gunel2021supervised,
  title={Supervised Contrastive Learning for Pre-trained Language Model Fine-tuning},
  author={Gunel, Beliz and Du, Jingfei and Conneau, Alexis and Stoyanov, Ves},
  booktitle={International Conference on Learning Representations (ICLR)},
  year={2021}
}

@article{chuang2020debiased,
  title={Debiased contrastive learning},
  author={Chuang, Ching-Yao and Robinson, Joshua and Lin, Yen-Chen and Torralba, Antonio and Jegelka, Stefanie},
  journal={Advances in neural information processing systems},
  volume={33},
  pages={8765--8775},
  year={2020}
}

@inproceedings{qu2021rocketqa,
  title={RocketQA: An Optimized Training Approach to Dense Passage Retrieval for Open‑Domain Question Answering},
  author={Qu, Yingqi and et al.},
  booktitle={"Proceedings of the 2021 Conference of the North American Chapter of the Association for Computational Linguistics: Human Language Technologies"},
  publisher = "Association for Computational Linguistics",
  doi = "10.18653/v1/2021.naacl-main.466",
  pages = "5835--5847",
  month = jun,
  year={2021}
}

@inproceedings{wang2024mitigating,
  title={Mitigating the impact of false negative in dense retrieval with contrastive confidence regularization},
  author={Wang, Shiqi and Zhang, Yeqin and Nguyen, Cam-Tu},
  booktitle={Proceedings of the AAAI Conference on Artificial Intelligence},
  volume={38},
  number={17},
  pages={19171--19179},
  year={2024}
}

@article{davani2022dealing,
  title={Dealing with disagreements: Looking beyond the majority vote in subjective annotations},
  author={Davani, Aida Mostafazadeh and D{\'\i}az, Mark and Prabhakaran, Vinodkumar},
  journal={Transactions of the Association for Computational Linguistics},
  volume={10},
  pages={92--110},
  year={2022},
  publisher={MIT Press One Rogers Street, Cambridge, MA 02142-1209, USA journals-info~…}
}

@inproceedings{plank2022problem,
  title={The “problem” of human label variation: On ground truth in data, modeling and evaluation},
  author={Plank, Barbara},
  booktitle={Proceedings of the 2022 conference on empirical methods in natural language processing},
  pages={10671--10682},
  year={2022}
}

@inproceedings{mokhberian2024capturing,
  title={Capturing perspectives of crowdsourced annotators in subjective learning tasks},
  author={Mokhberian, Negar and Marmarelis, Myrl and Hopp, Frederic and Basile, Valerio and Morstatter, Fred and Lerman, Kristina},
  booktitle={Proceedings of the 2024 Conference of the North American Chapter of the Association for Computational Linguistics: Human Language Technologies (Volume 1: Long Papers)},
  pages={7337--7349},
  year={2024}
}

@misc{clarkELECTRAPretrainingText2020,
  title = {{{ELECTRA}}: Pre-Training Text Encoders as Discriminators Rather than Generators},
  shorttitle = {Electra},
  author = {Clark, Kevin and Luong, Minh-Thang and Le, Quoc V. and Manning, Christopher D.},
  year = 2020,
  publisher = {arXiv},
  doi = {10.48550/ARXIV.2003.10555},
  urldate = {2026-10-05},
  copyright = {arXiv.org perpetual, non-exclusive license},
  langid = {english}
}

@misc{liuRoBERTaRobustlyOptimized2019,
  title = {{{RoBERTa}}: A Robustly Optimized {{BERT}} Pretraining Approach},
  shorttitle = {{{RoBERTa}}},
  author = {Liu, Yinhan and Ott, Myle and Goyal, Naman and Du, Jingfei and Joshi, Mandar and Chen, Danqi and Levy, Omer and Lewis, Mike and Zettlemoyer, Luke and Stoyanov, Veselin},
  year = 2019,
  publisher = {arXiv},
  doi = {10.48550/ARXIV.1907.11692},
  urldate = {2026-10-05},
  copyright = {arXiv.org perpetual, non-exclusive license},
  langid = {english}
}

@inproceedings{hu-etal-2023-supervised,
    title = "Supervised Adversarial Contrastive Learning for Emotion Recognition in Conversations",
    author = "Hu, Dou  and
      Bao, Yinan  and
      Wei, Lingwei  and
      Zhou, Wei  and
      Hu, Songlin",
    editor = "Rogers, Anna  and
      Boyd-Graber, Jordan  and
      Okazaki, Naoaki",
    booktitle = "Proceedings of the 61st Annual Meeting of the Association for Computational Linguistics (Volume 1: Long Papers)",
    month = jul,
    year = "2023",
    address = "Toronto, Canada",
    publisher = "Association for Computational Linguistics",
    url = "https://aclanthology.org/2023.acl-long.606/",
    doi = "10.18653/v1/2023.acl-long.606",
    pages = "10835--10852"
}

@inproceedings{liuEmoLLMsSeriesEmotional2024,
  title = {{{EmoLLMs}}: {{A}} Series of Emotional Large Language Models and Annotation Tools for Comprehensive Affective Analysis},
  shorttitle = {{{EmoLLMs}}},
  booktitle = {{{KDD}} '24: {{The}} 30th {{ACM SIGKDD Conference}} on {{Knowledge Discovery}} and {{Data Mining}}},
  author = {Liu, Zhiwei and Yang, Kailai and Xie, Qianqian and Zhang, Tianlin and Ananiadou, Sophia},
  year = 2024,
  month = aug,
  pages = {5487--5496},
  publisher = {ACM},
  address = {Barcelona Spain},
  doi = {10.1145/3637528.3671552},
  urldate = {2026-10-05},
  isbn = {979-8-4007-0490-1},
  langid = {english}
}

@inproceedings{tu-etal-2023-training,
    title = "A Training-Free Debiasing Framework with Counterfactual Reasoning for Conversational Emotion Detection",
    author = "Tu, Geng  and
      Jing, Ran  and
      Liang, Bin  and
      Yang, Min  and
      Wong, Kam-Fai  and
      Xu, Ruifeng",
    editor = "Bouamor, Houda  and
      Pino, Juan  and
      Bali, Kalika",
    booktitle = "Proceedings of the 2023 Conference on Empirical Methods in Natural Language Processing",
    month = dec,
    year = "2023",
    address = "Singapore",
    publisher = "Association for Computational Linguistics",
    url = "https://aclanthology.org/2023.emnlp-main.967/",
    doi = "10.18653/v1/2023.emnlp-main.967",
    pages = "15639--15650"
}

@inproceedings{EICL,
author = {Ren, Zhaochun and Yang, Zhou and Ye, Chenglong and Sun, Haizhou and Chen, Chao and Zhu, Xiaofei and Liao, Xiangwen},
title = {Fine-Grained Emotion Recognition via In-Context Learning},
year = {2025},
isbn = {9798400720406},
publisher = {Association for Computing Machinery},
address = {New York, NY, USA},
url = {https://doi.org/10.1145/3746252.3761319},
doi = {10.1145/3746252.3761319},
booktitle = {Proceedings of the 34th ACM International Conference on Information and Knowledge Management},
pages = {2503–2513},
numpages = {11},
location = {Seoul, Republic of Korea},
series = {CIKM '25}
}

\appendix

\end{document}